\documentclass[10pt,twocolumn,letterpaper]{article}
\usepackage[pagenumbers]{cvpr}
\usepackage{amsmath,amssymb}
\usepackage{graphicx}
\usepackage{xcolor}
\usepackage{booktabs,multirow,array,tabularx}
\usepackage{algorithm}
\usepackage{algpseudocode}
\usepackage{placeins}
\newlength{\OverviewHeight}
\newlength{\MechanismHeight}
\newlength{\RolloutRGBHeight}
\newlength{\RolloutBEVHeight}
\newlength{\RolloutActionHeight}
\definecolor{cvprblue}{rgb}{0.21,0.49,0.74}
\usepackage[pagebackref,breaklinks,colorlinks,allcolors=cvprblue]{hyperref}
\def\confName{CVPR}
\def\confYear{2027}
\title{CoReMem: Coverage-Aware Multi-Resolution Spatial Memory for Vision-Language Navigation}
\author{
    \textbf{Han Zhou}\textsuperscript{1,*} 
    \textbf{Ruiqi Zeng}\textsuperscript{1,*} 
    \textbf{Lucy Jiao}\textsuperscript{1} 
    \textbf{Zhejia Wen}\textsuperscript{1} 
    \textbf{Jianya Guo}\textsuperscript{1} \\[3pt]
    \textbf{Tengteng Pan}\textsuperscript{1,\dag} 
    \textbf{Xiao Song}\textsuperscript{1,\dag} \\[6pt]
    \textsuperscript{1}SenseTime Research\\[3pt]
    {\small
    \textsuperscript{*}Equal contribution
    \quad
    \textsuperscript{\dag}Corresponding authors
    }\\[3pt]
}
\begin{document}
\twocolumn[{%
    \renewcommand\twocolumn[1][]{#1}%
    \maketitle
}]

\raggedbottom
\begin{abstract}
Vision-language navigation (VLN) requires agents to integrate spatial information across time under partial observability. However, accumulated environmental information poses a challenge to the bounded context of vision-language models (VLMs), making it difficult to balance global spatial coverage and fine-grained local geometry. We propose \textbf{CoReMem}, a coverage-aware multi-resolution spatial memory framework that enables effective utilization of long-term spatial information under a fixed representation budget through structured bird's-eye-view (BEV) representations and adaptive spatial organization. CoReMem incrementally fuses cross-view RGB-depth (RGB-D) observations in a unified world coordinate system to construct persistent multi-resolution BEV memory. We introduce a \textbf{coverage-guided coarse-to-fine spatial allocation mechanism} that preserves the structure of explored environments while adaptively refining local geometry within a fixed node budget. In addition, an object-centric semantic memory with ownership-consistent region organization, together with a type-aware spatial interaction encoder, integrates multi-scale geometric structures and cross-view semantic relationships into compact spatial representations that condition a frozen vision-language navigation policy. Experiments on Room-to-Room Continuous Environments (R2R-CE) and Room-Across-Room (RxR-CE) unseen validation splits achieve success rate/path-length-weighted success (SR/SPL) of \textbf{63.8\%/57.6\%} and \textbf{61.8\%/53.5\%}, respectively.
\end{abstract}

\section{Introduction}
\label{sec:introduction}

\begin{figure}[!t]
    \centering
    \includegraphics[
        width=\columnwidth,
        keepaspectratio
    ]{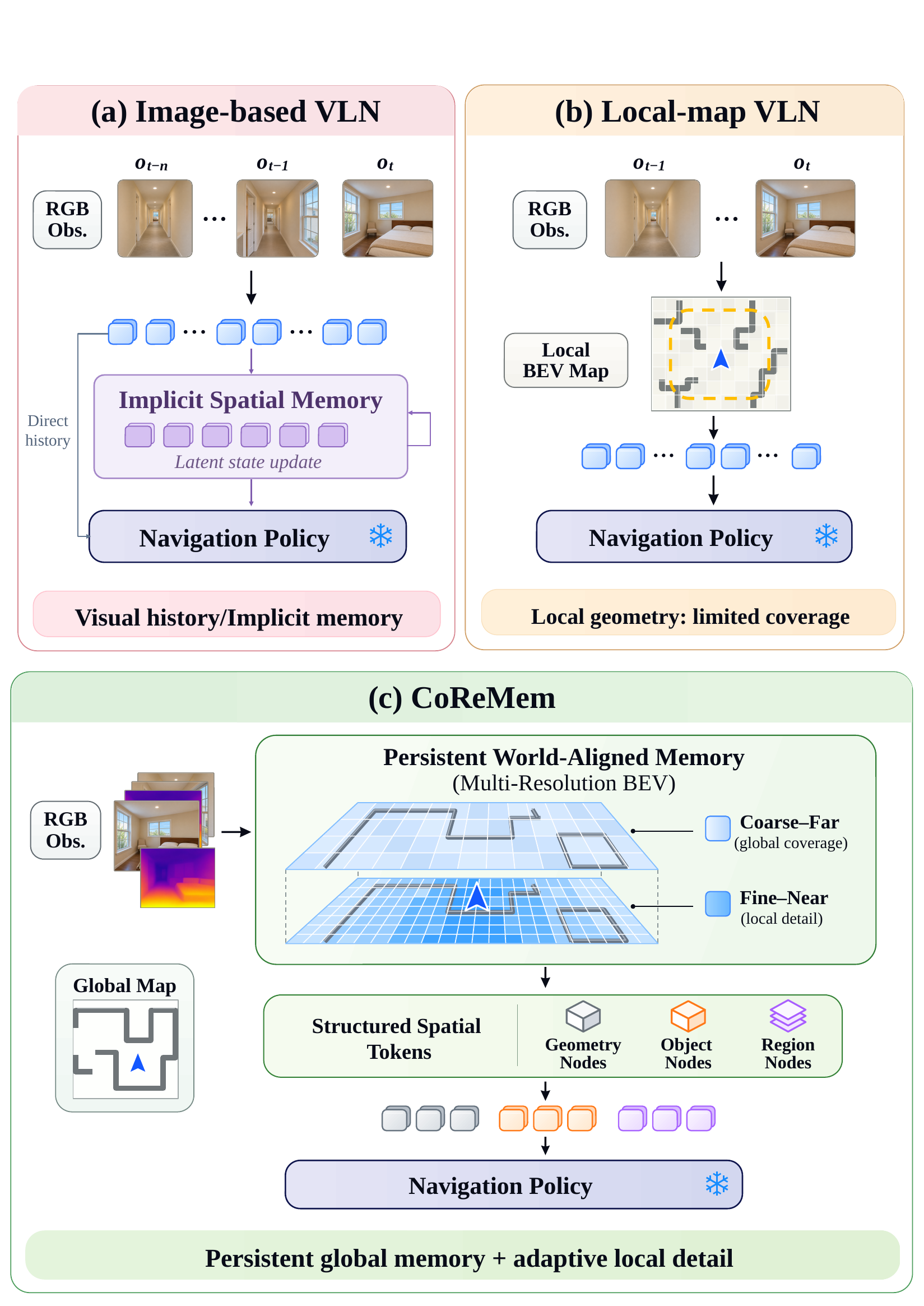}

    \caption{\textbf{Representative spatial representations for vision-language navigation (VLN).} (a) Visual history and implicit memory. (b) Fixed-range local bird's-eye-view (BEV). (c) Persistent multi-resolution memory with object--region semantics.}
    \label{fig:comparison}
\end{figure}

Vision-language navigation (VLN) requires agents to navigate
unseen environments by following natural-language instructions
and interpreting sequential visual
observations~\cite{respadexp_r2r,respadexp_vlnce}.
Figure~\ref{fig:comparison} contrasts visual-history, local-map,
and persistent multi-resolution spatial representations.
Under partial observability, exploration continually adds
spatial evidence, yet the policy has a bounded context
for each decision.
The challenge is therefore not simply to remember more,
but to organize accumulated evidence into a compact
representation that preserves useful spatial structure.

Recent work enhances navigation through visual-history
compression~\cite{zhang2025uninavid,wei2026streamvln},
implicit or hybrid spatial
representations~\cite{zeng2026janusvln,wang2024hnr,wang2025g3dlf},
and explicit grid, topological, or semantic
memory~\cite{chen2022duet,wang2023gridmm,zhang2025mapnav,an2023bevbert}.
Geometry-aware BEV and hierarchical scene representations
further enrich spatial
context~\cite{respadexp_gavln,li2026hsgm,wang2025dynam3d}.
These developments motivate a complementary question:
\emph{what spatial structure should be preserved when
persistent memory is organized into a fixed number
of map tokens?}

Bounding token count alone does not determine which
spatial evidence remains represented.
Selecting nearby cells can omit distant observations,
whereas uniform coarsening can obscure local geometry.
Independently selecting objects and regions can also
retain a region while excluding its owner.
We formulate this as budgeted spatial organization with
two structural requirements: preserving observed geometric
support during refinement and retaining object--region
associations during semantic selection.

We present \textbf{CoReMem}, a coverage-aware
multi-resolution spatial memory framework that separates
persistent memory accumulation from fixed-budget
representation construction.
CoReMem incrementally integrates RGB-depth (RGB-D) observations
using provided poses and maintains geometric and
object-centric memories in a shared world frame.
Its \emph{Coverage-Constrained Spatial Abstraction}
(CCSA) prioritizes finer geometry near the agent
while retaining coarse summaries elsewhere.
Complete observed-child replacement preserves the
support of selected roots without ancestor--descendant
duplication.
This guarantee covers all observed geometric support
when the coarsest roots fit the budget, and only
retained roots otherwise.
Object-first selection additionally ensures that every
selected region has a represented owner.

The map interface reserves 80 geometric, 32 object,
and 32 region slots.
A type-aware spatial encoder models their relations
and produces embeddings that condition a frozen navigation
policy alongside visual observations and the instruction.
Action supervision, masked reconstruction, and
observation--text alignment train the map-side modules.
The fixed budget bounds map-token positions, not persistent
storage or end-to-end computation.

Our main contributions are:
\begin{itemize}
    \item \textbf{Coverage-preserving spatial organization.}
    We introduce CCSA to allocate geometric resolution
    within a fixed node budget through non-overlapping
    hierarchical refinement that preserves the observed
    support of retained roots.

    \item \textbf{Ownership-consistent semantic integration.}
    We combine object identities and observed regions
    through ownership-consistent selection and type-aware
    encoding, connecting geometric and semantic memory
    to a fixed-length map input.

    \item \textbf{Empirical evaluation.}
    CoReMem achieves SR/SPL of 63.8\%/57.6\% on R2R-CE
    and 61.8\%/53.5\% on RxR-CE unseen validation splits.
    Compared with our persistent single-scale variant
    using the same geometric node budget, it improves
    R2R-CE SR/SPL by 2.9/3.4 percentage points.
\end{itemize}

\section{Related Work}
\label{sec:related_work}

\paragraph{Temporal history modeling for VLN.}
Historical observations provide contextual information
for navigation under partial observability.
HAMT~\cite{chen2021hamt} models multimodal navigation
context using observation history, while
NaviLLM~\cite{zheng2024navillm} unifies embodied tasks
under a generative decision-making interface.
NaVid~\cite{zhang2024navid} predicts navigation actions
from monocular RGB video, while
NaVILA~\cite{cheng2025navila} connects language-described
mid-level actions with a learned locomotion policy.
Aux-Think~\cite{wang2025auxthink} introduces training-time
reasoning supervision while retaining direct action
prediction at inference.
Uni-NaVid~\cite{zhang2025uninavid} and
StreamVLN~\cite{wei2026streamvln} improve inference
efficiency through video-feature management and
SlowFast context modeling, respectively.
Such approaches support navigation through temporal
context, with the retained information shaped by their
history selection and compression strategies.

\paragraph{Implicit and hybrid spatial representations.}
Spatial information can also be maintained through
learned neural representations rather than explicit
maps alone.
JanusVLN~\cite{zeng2026janusvln} maintains separate
spatial-geometric and visual-semantic memories using
compact neural representations.
Historical key--value caches from the two encoders
support incremental memory updates through initial
and sliding windows.
HNR~\cite{wang2024hnr} combines a spatially indexed
3D feature cloud with a hierarchical neural radiance
representation to predict semantic features at candidate
viewpoints for lookahead navigation.
VLN-3DFF~\cite{wang2025vln3dff} uses 3D feature fields
to predict novel-view representations for monocular
navigation, while g3D-LF~\cite{wang2025g3dlf} learns
generalizable, language-aligned 3D feature fields
for embodied tasks.
MonoDream~\cite{wang2026monodream} uses latent panoramic
feature prediction to enrich representations learned
from monocular observations.
These approaches bridge temporal modeling and explicit mapping, showing that spatial memory need not rely on conventional grids or topological maps.

\paragraph{Explicit spatial representations and memory.}
A complementary line of work organizes environmental
observations through explicit spatial structures.
DUET~\cite{chen2022duet} combines topological reasoning
with local visual grounding;
GridMM~\cite{wang2023gridmm} aggregates past observations
in an evolving grid memory; and
BEV Scene Graph~\cite{liu2023bsg} maintains a global graph
of local BEV representations.
BEVBert~\cite{an2023bevbert} combines local metric
and global topological maps.
ETPNav~\cite{an2025etpnav} constructs online topological
maps to connect long-range planning with obstacle-avoiding
control in continuous environments.
MapNav~\cite{zhang2025mapnav} maintains an annotated
semantic map.
Recent approaches include compact geometry-aware BEV
representations in GA-VLN~\cite{respadexp_gavln},
semantic-geometric hierarchies for high-level planning
in HSGM~\cite{li2026hsgm}, task-driven map learning
in MapDream~\cite{lian2026mapdream}, and hierarchical
spatial cognitive memory in
SpaceVLN~\cite{deng2026spacevln}.
Dynam3D~\cite{wang2025dynam3d} organizes posed RGB-D
observations into dynamically updated patch--instance--zone
representations for navigation.
In broader language-guided robotic tasks,
VLMaps~\cite{huang2023vlmaps} combines pretrained
visual-language features with geometric reconstruction,
while ConceptGraphs~\cite{gu2024conceptgraphs} constructs
object-centric 3D scene graphs through multi-view association.

CoReMem combines persistent multi-resolution geometric
BEV memory with object-centric semantic memory under
a fixed node budget.
Rather than treating global map construction itself
as the contribution, we focus on allocating geometric
resolution while retaining the observed support of
selected roots.
Ownership-consistent object--region selection preserves
instance--support associations, and a type-aware spatial
encoder integrates these heterogeneous nodes into
compact embeddings for a frozen navigation policy.
\begin{figure*}[!t]
    \centering
    \includegraphics[width=0.98\textwidth]{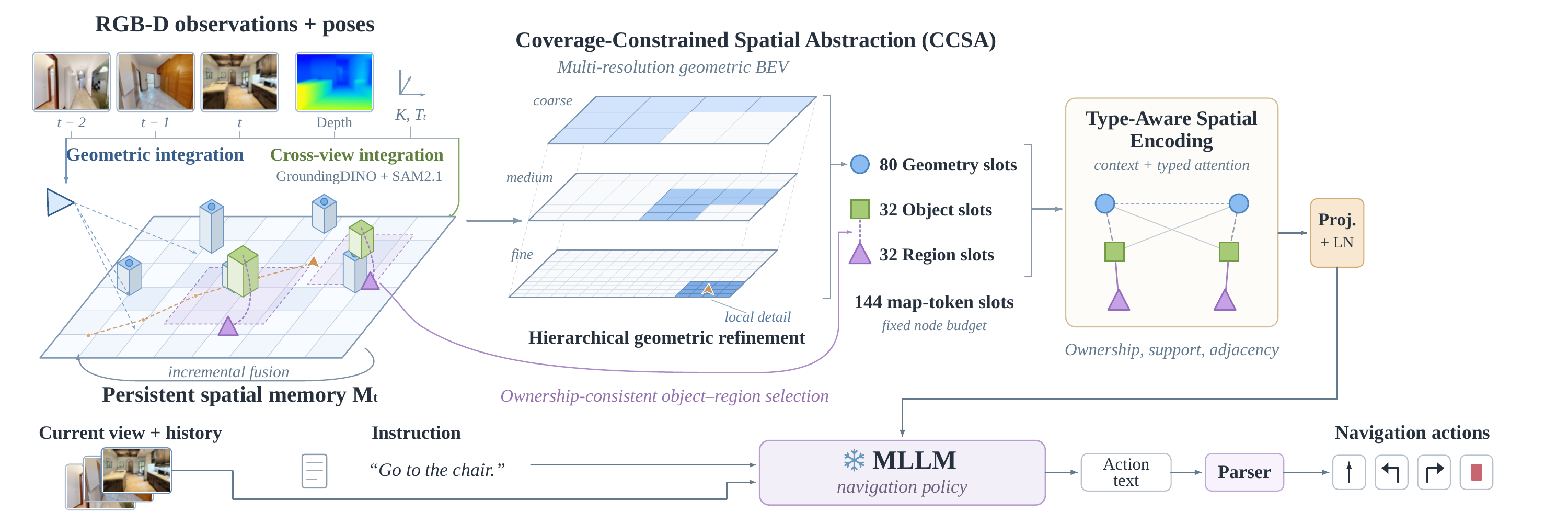}
\caption{\textbf{Overview of CoReMem.} RGB-depth (RGB-D) observations update persistent spatial memory. Coverage-Constrained Spatial Abstraction (CCSA) combines geometric refinement with ownership-consistent object--region selection under a fixed node budget. The type-aware encoder produces map embeddings for the frozen navigation policy.}
    \label{fig:coremem_overview}
\end{figure*}

\section{Method}
\label{sec:method}

\subsection{Overview}
\label{sec:method_overview}

CoReMem combines multi-resolution geometric BEV memory
with object-centric semantic memory.
The geometric component maintains world-aligned
free-space and surface-hit evidence, while object and
region nodes describe cross-view instances and their
observed spatial support.
As shown in Figure~\ref{fig:coremem_overview},
Coverage-Constrained Spatial Abstraction (CCSA)
organizes these complementary sources into a fixed-budget
node representation through hierarchical geometric
refinement and ownership-consistent semantic selection.
A type-aware spatial encoder then produces map embeddings
that condition a frozen navigation policy.

Formally, given an instruction $\mathcal I$, the agent at time step $t$ receives an RGB image $I_t$, a depth observation $D_t$, camera intrinsics $K$, and the world-frame poses of the camera and the agent, denoted by $T_{c,t}^{w}$ and $T_{a,t}^{w}$. We denote the full observation by $o_t$. CoReMem maintains a persistent spatial memory $M_t$ and transforms it into a fixed-budget structured representation $Z_t$ for policy conditioning:
\begin{equation}
\begin{aligned}
M_t &= \mathcal{U}(M_{t-1},o_t),\\
Z_t &= f_{\theta}\!\left(\mathcal{S}_{\mathbf B}(M_t;T_{a,t}^{w})\right).
\end{aligned}
\label{eq:coremem_overview}
\end{equation}
where $\mathcal{U}$ denotes incremental memory fusion, $\mathcal{S}_{\mathbf{B}}$ is the CCSA operator under node budget $\mathbf{B}$, and $f_{\theta}$ is the learnable spatial encoder. In our implementation, $\mathbf{B}=(80,32,32)$ denotes geometry, object, and region slots, yielding $Z_t \in \mathbb{R}^{144 \times 2560}$ in Eq.~\eqref{eq:coremem_overview}.

Here, multi-resolution refers to the geometric cell hierarchy; object and region nodes provide complementary instance semantics and observed spatial support. The resulting map embeddings are injected into a frozen
Qwen3-VL-4B~\cite{bai2025qwen3vl} navigation policy together
with visual history and the language instruction. During map-side training, only the spatial encoder and auxiliary heads are optimized, while the navigation and perception backbones remain frozen.

\subsection{Hierarchical Geometric Memory}
\label{sec:geomemory}

\subsubsection{World-aligned geometric integration}
To establish a consistent spatial reference across viewpoints, CoReMem incrementally fuses RGB-depth (RGB-D) observations into a world-aligned geometric memory. For a pixel $(u,v)$ with depth value $d = D_t(u,v)$, its 3D point in the camera frame is back-projected as
\begin{equation}
\mathbf{p}_c =
\begin{bmatrix}
(u-c_x)d/f_x \\
-(v-c_y)d/f_y \\
-d
\end{bmatrix},
\quad
\mathbf{p}_w = R_{c,t}^{w}\mathbf{p}_c + \mathbf{t}_{c,t}^{w}
\label{eq:backproj}
\end{equation}
Using Eq.~\eqref{eq:backproj}, we map valid pixels with camera intrinsics $(f_x, f_y, c_x, c_y)$ and pose components $R_{c,t}^{w},\mathbf{t}_{c,t}^{w}$ from $T_{c,t}^{w}$. Along each valid depth ray, we accumulate free-space evidence before the endpoint and surface-hit evidence at the endpoint, producing a persistent geometric map through temporal fusion.

The geometric memory is organized into world-aligned
BEV cells with a base horizontal resolution of $0.25\,\mathrm{m}$.
To balance spatial coverage and local detail, we maintain
a hierarchy of horizontal resolutions defined by Eq.~\eqref{eq:multires_levels}:
\begin{equation}
r_{\ell} = 0.25 \cdot 2^{\ell}\,\mathrm{m},
\qquad
\ell \in \{0,\ldots,6\},
\label{eq:multires_levels}
\end{equation}
corresponding to resolutions from $0.25\,\mathrm{m}$ to $16\,\mathrm{m}$; $\ell$ is the hierarchy level. 
Coarse cells summarize the observed geometric evidence within their spatial support. Refinement replaces a coarse summary with summaries of its observed subregions, exposing finer spatial variation without introducing new observations.

\subsubsection{Coverage-constrained spatial abstraction}
The geometric component of CCSA represents observed spatial support
with a non-overlapping set of hierarchical cells under a fixed node
budget $B_g=80$. Let $\mathcal G$ be the persistent geometric hierarchy,
$\Omega(v)$ the support of node $v$, and $\mathcal C_{\mathrm{obs}}(v)$ its observed children. Coarse cells summarize extended observed regions,
while refinement allocates additional resolution near the agent. Algorithm~\ref{alg:coremem_coverage_selection}
summarizes the procedure. The initial representation consists of the observed
$16\,\mathrm{m}$ root cells in the persistent geometric hierarchy. If the number of these roots exceeds $B_g$, only the nearest roots are retained, and the coverage guarantee is restricted to their observed support.
Otherwise, all observed roots are retained before refinement.

\begin{algorithm}[!t]
\caption{CCSA: Geometric Abstraction}
\label{alg:coremem_coverage_selection}
\begingroup
\small
\algrenewcommand{\algorithmicrequire}{\textbf{Input:}}
\algrenewcommand{\algorithmicensure}{\textbf{Output:}}
\begin{algorithmic}[1]
\Require Map $\mathcal G$, agent position $\mathbf p$, budget $B_g$.
\Ensure Nodes $\mathcal V$, retained support $\Omega^\star$, overflow flag $\kappa$.
\State $\mathcal R \gets \operatorname{ObservedRoots}(\mathcal G)$
\State $\kappa \gets (|\mathcal R| > B_g)$
\If{$\kappa$}
    \State $\mathcal V \gets \operatorname{RetainNearest}(\mathcal R,\mathbf p,B_g)$
    \State \Return $(\mathcal V,\bigcup_{v\in\mathcal V}\Omega(v),\kappa)$
\EndIf
\State $\mathcal V \gets \mathcal R$; $\quad\Omega^\star \gets \bigcup_{v\in\mathcal R}\Omega(v)$
\For{each refinement stage $s$ in order}
    \While{a feasible refinement exists for $s$}
        \State $v^\star \gets \operatorname{SelectByPriority}(\mathcal V,s)$
        \State $\mathcal V \gets (\mathcal V\setminus\{v^\star\})\cup\mathcal C_{\mathrm{obs}}(v^\star)$
    \EndWhile
\EndFor
\State \Return $(\operatorname{SortByKey}(\mathcal V),\Omega^\star,\kappa)$
\end{algorithmic}
\smallskip
\noindent\textit{Stages:} near--$0.5\,\mathrm{m}$, near--$0.25\,\mathrm{m}$, mid--$1\,\mathrm{m}$, and far--$2\,\mathrm{m}$.
\endgroup
\end{algorithm}

Let $\mathcal C_{\mathrm{obs}}(v)$ contain all observed immediate
children of node $v$. A refinement replaces $v$ with this complete
child set only if it provides positive resolution gain and satisfies
\[
|\mathcal V|-1+|\mathcal C_{\mathrm{obs}}(v)|\le B_g.
\]
The stages prioritize nearby support within $2\,\mathrm{m}$, first targeting
$0.5\,\mathrm{m}$ and then $0.25\,\mathrm{m}$ resolution, followed by intermediate
support at $2$--$5\,\mathrm{m}$ targeting $1\,\mathrm{m}$ and distant support at
$5\,\mathrm{m}$ or beyond targeting $2\,\mathrm{m}$. At each stage, priority is given to replacements requiring no additional slots, followed by refinements ranked by resolution gain per added slot; ties are resolved by distance and a stable grid key.

\paragraph{Coverage consistency.}
Let $\Omega(v)$ denote the set of indexed finest-level
map elements represented by node $v$, and let
$\Omega^\star$ be the support retained at initialization.
The selected nodes form a hierarchy cut without
ancestor--descendant redundancy and satisfy
\[
\biguplus_{v\in\mathcal V}\Omega(v)=\Omega^\star,
\qquad |\mathcal V|\le B_g.
\]
where $\biguplus$ denotes a disjoint union. Initially, distinct roots
have disjoint support. A complete-child replacement partitions a
parent's observed support without changing its union or overlapping
other selected cells. The coverage property therefore holds after
every refinement. This is a property of the selection procedure,
not an assumption about navigation success.

When all observed roots fit within the budget, $\Omega^\star$
contains the complete observed base-cell support. Under root
budget overflow, the guarantee applies only to the retained roots.
Coverage refers to representation of observed support, not lossless
reconstruction of its fine-scale geometry. In particular, unobserved
locations inside a coarse cell remain unknown rather than becoming
known free space.

\subsection{Object-Centric Semantic Memory}
\label{sec:objregion}

\subsubsection{Cross-view instance integration}
Beyond geometry, CoReMem maintains object-centric semantic memory across time. We use frozen Grounding DINO Base~\cite{liu2024groundingdino}
and SAM 2.1 Hiera Base+~\cite{ravi2025sam2} to detect
open-vocabulary instances and obtain corresponding masks. Grounding DINO provides detections over a fixed set of 55 phrases, and SAM 2.1 produces instance masks for the detected objects. After filtering unreliable depth support, valid instance pixels are projected into the world frame, providing a unified spatial reference for cross-view association.

For each instance observation, we compute a quality weight
\begin{equation}
w_i = q_i^{\mathrm{det}} \, q_i^{\mathrm{mask}} \, \rho_i^{\mathrm{depth}},
\label{eq:instance_weight}
\end{equation}
where $q_i^{\mathrm{det}}$, $q_i^{\mathrm{mask}}$, and $\rho_i^{\mathrm{depth}}$ in Eq.~\eqref{eq:instance_weight} denote detection confidence, mask quality, and valid-depth support ratio, respectively. Cross-view instances are associated online using spatial proximity, appearance cues, and observed support, resulting in persistent object identities and attributes.
Each object node summarizes a persistently associated
instance, retaining its spatial attributes and
observation-derived visual-semantic information.
Object nodes therefore complement the geometric cells
with instance-level semantics, rather than assigning
a semantic label to every BEV cell.

\subsubsection{Ownership-consistent semantic abstraction}
Region nodes describe connected components of an
object's observed footprint in world coordinates.
Whereas an object node summarizes a persistent instance,
a region node describes a spatially localized part of
its observed support. Region nodes are associated with
object instances; they are neither room partitions nor
additional levels of the geometric hierarchy.

Let $\mathcal V_t^o$ and $\mathcal V_t^r$ be the retained object
and region sets. Objects are selected first; region candidates are
then restricted to those belonging to retained objects. Thus,
\[
\operatorname{owner}(r)\in\mathcal V_t^o,
\qquad \forall r\in\mathcal V_t^r,
\]
with $|\mathcal V_t^o|\le B_o$ and $|\mathcal V_t^r|\le B_r$.
Every selected region consequently retains a resolvable object
owner. Independently truncating objects and regions could violate
this condition even when the two individual budgets are satisfied.
This structural constraint preserves instance--region associations;
it does not guarantee that the underlying detections or cross-view
associations are error-free.

Together, geometry, object, and region nodes form a typed spatial graph. We explicitly encode three types of relations: \emph{ownership} between objects and regions, \emph{support} between semantic nodes and geometry, and \emph{adjacency} between neighboring geometric nodes.

\subsection{Type-Aware Spatial Encoding}
\label{sec:encoder}

\subsubsection{Confidence-aware node encoding}
We organize geometry, object, and region nodes into a fixed layout with $80$, $32$, and $32$ slots, respectively. Each node is represented by geometric descriptors, auxiliary statistics, and semantic features when available. To modulate the contribution of semantic cues according to observation reliability, we use the confidence gate in Eq.~\eqref{eq:confidence_gate}:
\begin{equation}
\gamma_i = \frac{w_i}{1+w_i}.
\label{eq:confidence_gate}
\end{equation}
The initial node representation is defined as
\begin{equation}
\begin{aligned}
\mathbf h_i^{(0)} ={}&
P_{\mathrm{base}}([\mathbf g_i;\mathbf u_i])\\
&+\gamma_i v_i\sum_{q\in\mathcal{Q}}P_{q}(\mathbf s_i^{(q)})
+\mathbf e_{\tau_i}^{\mathrm{type}}+\mathbf e_{\ell_i}^{\mathrm{scale}},
\end{aligned}
\label{eq:node_init}
\end{equation}
where $\mathbf g_i,\mathbf u_i$ are descriptors/statistics, $P_{\mathrm{base}},P_q$ are learned projections, and $\mathbf s_i^{(q)}$ is channel $q$. Here $\mathcal{Q}=\{\mathrm{query},\mathrm{text},\mathrm{SAM}\}$, $v_i$ is joint validity, $\tau_i$ is node type, and $\ell_i$ is scale. For geometric nodes, the semantic term is disabled with $v_i=0$; other nodes use available semantic features. This is the initialization in Eq.~\eqref{eq:node_init}.
\subsubsection{Relation-aware attention}
Given the CCSA nodes, the encoder first applies two layers of contextual self-attention and then performs typed spatial interaction to model geometry--object--region dependencies. The attention score between node $i$ and node $j$ is
\begin{equation}
\begin{aligned}
e_{ij}={}&\frac{(W_{Q}\mathbf h_i)^\top(W_{K}\mathbf h_j)}{\sqrt{d_{h}}}\\
+b_{\mathrm{type}}(\tau_i,\tau_j)
&+b_{\mathrm{spatial}}(\Delta\mathbf p_{ij},\ell_i,\ell_j)
+b_{\mathrm{rel}}(r_{ij}).
\end{aligned}
\label{eq:typed_attention}
\end{equation}
where $W_{Q},W_{K}$ are learned projections, $d_{h}$ is the head dimension, $\Delta\mathbf p_{ij}$ is relative displacement, and $r_{ij}$ is the graph relation; the biases in Eq.~\eqref{eq:typed_attention} encode type, layout, and relation. CCSA selects entities, while the encoder models their interactions.

\subsubsection{Policy conditioning}
After typed interaction, node representations are projected into the input space of the frozen navigation policy:
\begin{equation}
\begin{aligned}
\mathbf z_i=m_i\big[&\operatorname{LN}(W_{\mathrm{out}}\mathbf h_i)\\
&+\widetilde{\mathbf e}_{\tau_i}^{\mathrm{type}}
+\widetilde{\mathbf e}_{\ell_i}^{\mathrm{scale}}\big],
\end{aligned}
\label{eq:policy_projection}
\end{equation}
Equation~\eqref{eq:policy_projection} uses $W_{\mathrm{out}}$ as a learned projection, $m_i$ is the validity mask, the tilded terms are projected type/scale embeddings, and $\operatorname{LN}$ is layer normalization. These embeddings fill reserved map-token positions and condition the frozen Qwen3-VL-4B policy with visual history and the instruction.

\paragraph{Representation budget.}
The fixed budget bounds map-token positions, not persistent
storage or total computation.
Unused slots receive zero embeddings, preserving the fixed
policy interface as memory grows.
Visual and language inputs are outside this map-token budget.

\subsection{Joint Representation Learning}
\label{sec:training}

We train only the map-side modules while keeping Grounding DINO, SAM 2.1, and the Qwen backbone frozen. The training objective combines navigation action supervision, masked map reconstruction, and observation-text alignment.

\paragraph{Action supervision.}
The navigation branch uses the full map representation and optimizes the autoregressive action loss:
\begin{equation}
\mathcal{L}_{\mathrm{act}}
=
-\frac{1}{|\mathcal{Y}_t|}
\sum_{j\in\mathcal{Y}_t}
\log p_{\phi}(y_j \mid \mathcal{H}_t, Z_t, \mathcal I, y_{<j}),
\label{eq:loss_act}
\end{equation}
where Eq.~\eqref{eq:loss_act} uses $\mathcal{Y}_t$ as the set of valid action-token positions, $\mathcal{H}_{t}$ is visual history, $y_j$ is the $j$th action token, and $\phi$ are frozen policy parameters. Gradients through $Z_t$ update only the spatial encoder.

\paragraph{Masked map reconstruction.}
We independently zero-mask valid semantic feature groups and geometric descriptors with probability $0.25$. The reconstruction branch omits explicit relation inputs and uses the original features and relations as fixed targets.
The auxiliary loss is
\begin{equation}
\mathcal{L}_{\mathrm{aux}}
=
0.1\mathcal{L}_{\mathrm{sem}}
+
0.1\mathcal{L}_{\mathrm{geo}}
+
0.05\mathcal{L}_{\mathrm{rel}},
\label{eq:loss_aux}
\end{equation}
where Eq.~\eqref{eq:loss_aux} uses $\mathcal L_{\mathrm{sem}}$ with confidence-weighted cosine distance for masked semantic features,
$\mathcal L_{\mathrm{geo}}$ uses SmoothL1 for masked
geometric-node descriptors, and $\mathcal L_{\mathrm{rel}}$
uses class-balanced four-class cross-entropy on valid
node pairs.

\paragraph{Observation-text alignment.}
Detection phrases and their observation summaries are
encoded as normalized means of valid subword embeddings
from Qwen's frozen input embedding table.
Separate projection heads align object/region states and their mean-pooled representation with phrase and summary targets, respectively, using cosine-distance losses. This branch zeros DINO query and text features to reduce shortcuts, while retaining geometry, SAM appearance, auxiliary statistics, and relations.
The alignment loss in Eq.~\eqref{eq:loss_txt} is
\begin{equation}
\mathcal{L}_{\mathrm{txt}}
=
\mathcal{L}_{\mathrm{txt}}^{\mathrm{node}}
+
\mathcal{L}_{\mathrm{txt}}^{\mathrm{global}}.
\label{eq:loss_txt}
\end{equation}
where the node term aligns object/region states with phrase targets and the global term aligns the pooled observation summary with its text target.

\paragraph{Overall objective.}
The final training objective in Eq.~\eqref{eq:loss_total} is
\begin{equation}
\mathcal L
=\mathcal L_{\mathrm{act}}+\mathcal L_{\mathrm{aux}}
+0.1\mathcal L_{\mathrm{txt}}.
\label{eq:loss_total}
\end{equation}

\section{Experiments}
\label{sec:experiments}
\begin{table*}[t]
\centering
\caption{Comparison with existing methods on the R2R-CE and RxR-CE validation-unseen splits. Params. indicates the nominal vision-language model (VLM) backbone size; DAgger denotes reported Dataset Aggregation augmentation. NE is reported in meters, and OSR, SR, and SPL in percentages; nDTW is reported on its standard scale. ``--'' denotes unavailable or unverified values. Reported systems can differ in sensors, training data, and evaluation protocols.}
\label{tab:coremem_main}
\scriptsize
\setlength{\tabcolsep}{1.5pt}
\renewcommand{\arraystretch}{1.04}
\begin{tabular*}{\textwidth}{@{\extracolsep{\fill}}lccccccccccc@{}}
\toprule
\multirow{2}{*}{Methods} & \multirow{2}{*}{Venue} & \multirow{2}{*}{Params.} & \multirow{2}{*}{DAgger}
 & \multicolumn{4}{c}{R2R-CE} & \multicolumn{4}{c}{RxR-CE} \\
\cmidrule(lr){5-8}\cmidrule(l){9-12}
& & & & NE ($\mathrm{m}$)$\downarrow$ & OSR (\%)$\uparrow$ & SR (\%)$\uparrow$ & SPL (\%)$\uparrow$
        & NE ($\mathrm{m}$)$\downarrow$ & SR (\%)$\uparrow$ & SPL (\%)$\uparrow$ & nDTW$\uparrow$ \\
\midrule
CA-Nav~\cite{chen2025canav} & TPAMI 2025 & -- & -- & 7.58 & 48.0 & 25.3 & 10.8 & -- & -- & -- & -- \\
AO-Planner~\cite{chen2025aoplanner} & AAAI 2025 & -- & -- & 6.95 & 38.3 & 25.5 & 16.6 & -- & -- & -- & -- \\
InstructNav~\cite{long2025instructnav} & CoRL 2024 & -- & -- & 6.89 & -- & 31.0 & 24.0 & -- & -- & -- & -- \\
DreamNav~\cite{wang2025dreamnav} & arXiv 2025 & -- & -- & 7.06 & 41.0 & 32.8 & 29.0 & -- & -- & -- & -- \\
\midrule
VLN-3DFF~\cite{wang2025vln3dff} & CoRL 2024 & -- & $\checkmark$ & 5.95 & 55.8 & 44.9 & 30.4 & 8.79 & 25.5 & 18.1 & -- \\
g3D-LF~\cite{wang2025g3dlf} & CVPR 2025 & -- & $\checkmark$ & 5.70 & 59.5 & 47.2 & 34.6 & -- & -- & -- & -- \\
MapNav~\cite{zhang2025mapnav} & ACL 2025 & -- & $\checkmark$ & 4.93 & 53.0 & 39.7 & 37.2 & 8.95 & 22.1 & 20.2 & -- \\
Dynam3D~\cite{wang2025dynam3d} & NeurIPS 2025 & 7B & $\checkmark$ & 5.34 & 62.1 & 52.9 & 45.7 & -- & -- & -- & -- \\
\midrule
NaVid~\cite{zhang2024navid} & RSS 2024 & 7B & $\checkmark$ & 5.47 & 49.1 & 37.4 & 35.9 & -- & -- & -- & -- \\
Uni-NaVid~\cite{zhang2025uninavid} & RSS 2025 & 7B & $\checkmark$ & 5.58 & 53.3 & 47.0 & 42.7 & 6.24 & 48.7 & 40.9 & -- \\
NaVILA~\cite{cheng2025navila} & RSS 2025 & 7B & $\times$ & 5.22 & 62.5 & 54.0 & 49.0 & 6.77 & 49.3 & 44.0 & 58.8 \\
Aux-Think~\cite{wang2025auxthink} & NeurIPS 2025 & -- & $\checkmark$ & 6.08 & 60.0 & 54.8 & 46.9 & 6.24 & 52.2 & 40.2 & -- \\
MonoDream~\cite{wang2026monodream} & AAAI 2026 & -- & $\checkmark$ & 5.45 & 61.5 & 55.8 & 49.1 & -- & -- & -- & -- \\
StreamVLN~\cite{wei2026streamvln} & ICRA 2026 & 7B & $\checkmark$ & 4.98 & 64.2 & 56.9 & 51.9 & 6.22 & 52.9 & 46.0 & 61.9 \\
InternVLA-N1~\cite{internnav2025n1} & Tech. report 2025 & 8B & $\checkmark$ & 4.83 & 63.3 & 58.2 & 54.0 & 5.91 & 53.5 & 46.1 & 65.3 \\
NaVIDA~\cite{zhu2026navida} & arXiv 2026 & 3B & $\checkmark$ & \textbf{4.32} & \textbf{69.5} & 61.4 & 54.7 & 5.23 & 57.4 & 49.6 & 67.0 \\
\midrule
GA-VLN~\cite{respadexp_gavln} & CVPR 2026 & 7B & $\times$ & 4.80 & 67.6 & 61.0 & 55.2 & 5.88 & 55.4 & 45.2 & -- \\
\textbf{CoReMem (Ours)} & -- & \textbf{4B} & $\times$ & 4.55 & 68.9 & \textbf{63.8} & \textbf{57.6} & \textbf{4.81} & \textbf{61.8} & \textbf{53.5} & \textbf{70.2} \\
\bottomrule
\end{tabular*}
\end{table*}

\subsection{Experimental Setup}
\label{sec:exp_setup}

\paragraph{Benchmarks and Metrics.}
We evaluate CoReMem on the Room-to-Room Continuous Environments
(R2R-CE) and Room-Across-Room Continuous Environments (RxR-CE)
benchmarks~\cite{respadexp_r2r,respadexp_vlnce,ku2020rxr}
using the Habitat simulator~\cite{savva2019habitat}.
We report navigation error (NE), success rate (SR), and
success weighted by path length (SPL)~\cite{anderson2018evaluation},
together with oracle success rate (OSR) for R2R-CE and
normalized dynamic time warping (nDTW)~\cite{ilharco2019ndtw}
for RxR-CE.
The success threshold is $3$\,m.
R2R-CE evaluation uses a maximum of $400$ actions, with $1{,}839$ episodes in the full split.

\paragraph{Training data.}
We train the Qwen3-VL-4B navigation backbone on 4,284,488
RGB-based examples, comprising navigation and
inverse-dynamics tasks from R2R~\cite{respadexp_r2r},
StreamVLN-RxR~\cite{wei2026streamvln}, and
ScaleVLN~\cite{wang2023scalevln}, together with
trajectory-summarization tasks from EnvDrop~\cite{tan2019envdrop}.
The inverse dynamics modeling (IDM) training follows the
implementation of NaVIDA~\cite{zhu2026navida}.
For map-side training, we construct map-augmented data from
R2R-CE and RxR-CE by replaying training trajectories and pairing causal RGB-depth maps with demonstrated action targets.
The map-augmented dataset comprises $591{,}820$ decision samples,
including $137{,}200$ from R2R-CE and $454{,}620$ from English
RxR-CE, covering $30{,}815$ instruction episodes across $61$
training scenes.
Maps are constructed using only observations available up to
each decision, and the resulting samples are used to optimize
the map encoder and its auxiliary prediction heads, while the
navigation backbone and perception models remain frozen.

\paragraph{Implementation details.}
CoReMem uses Qwen3-VL-4B as the navigation backbone and
Grounding DINO Base with SAM 2.1 Hiera Base+ for instance perception,
using $55$ detection phrases.
The navigation and perception backbones remain frozen, while
the map encoder and auxiliary heads are trained.
Maps are built online from registered RGB-depth (RGB-D) observations,
camera intrinsics, and Habitat-provided poses.
The default allocation of $80$ geometry, $32$ object, and $32$
region nodes produces $144$ spatial tokens with $2560$-dimensional
embeddings, with geometry resolutions ranging from $0.25$ to $16$\,m.
Each decision uses up to $8$ uniformly sampled historical images
and the current image, resized to $308\times252$, together with the accumulated map.
We inherit the NaVIDA~\cite{zhu2026navida} action executor,
using a forward step of 0.25\,m and a turn angle of $15^\circ$.

\subsection{Comparison with Existing Methods}
\label{sec:comparison}
Table~\ref{tab:coremem_main} compares CoReMem with reported results on
R2R-CE and RxR-CE validation-unseen splits. CoReMem uses RGB-depth observations and Habitat-provided poses; comparisons with reported systems are therefore contextual rather than controlled ablations.

CoReMem achieves 63.8\% SR and 57.6\% SPL
on R2R-CE validation-unseen, and 61.8\% SR and 53.5\% SPL
on RxR-CE validation-unseen.
Compared with the published GA-VLN results~\cite{respadexp_gavln},
these scores correspond to SR and SPL improvements of 2.8 and 2.4
percentage points, respectively, on R2R-CE and 6.4 and 8.3
percentage points, respectively, on RxR-CE.
On RxR-CE, CoReMem also achieves an nDTW of 70.2, compared with
67.0 reported for NaVIDA~\cite{zhu2026navida}.
These results are obtained with a 4B navigation backbone using
RGB-depth observations and Habitat-provided poses.

\subsection{Ablation Studies on R2R-CE}
\label{sec:ablations}
\begin{figure*}[!t]
    \centering
    \includegraphics[width=\textwidth]
    {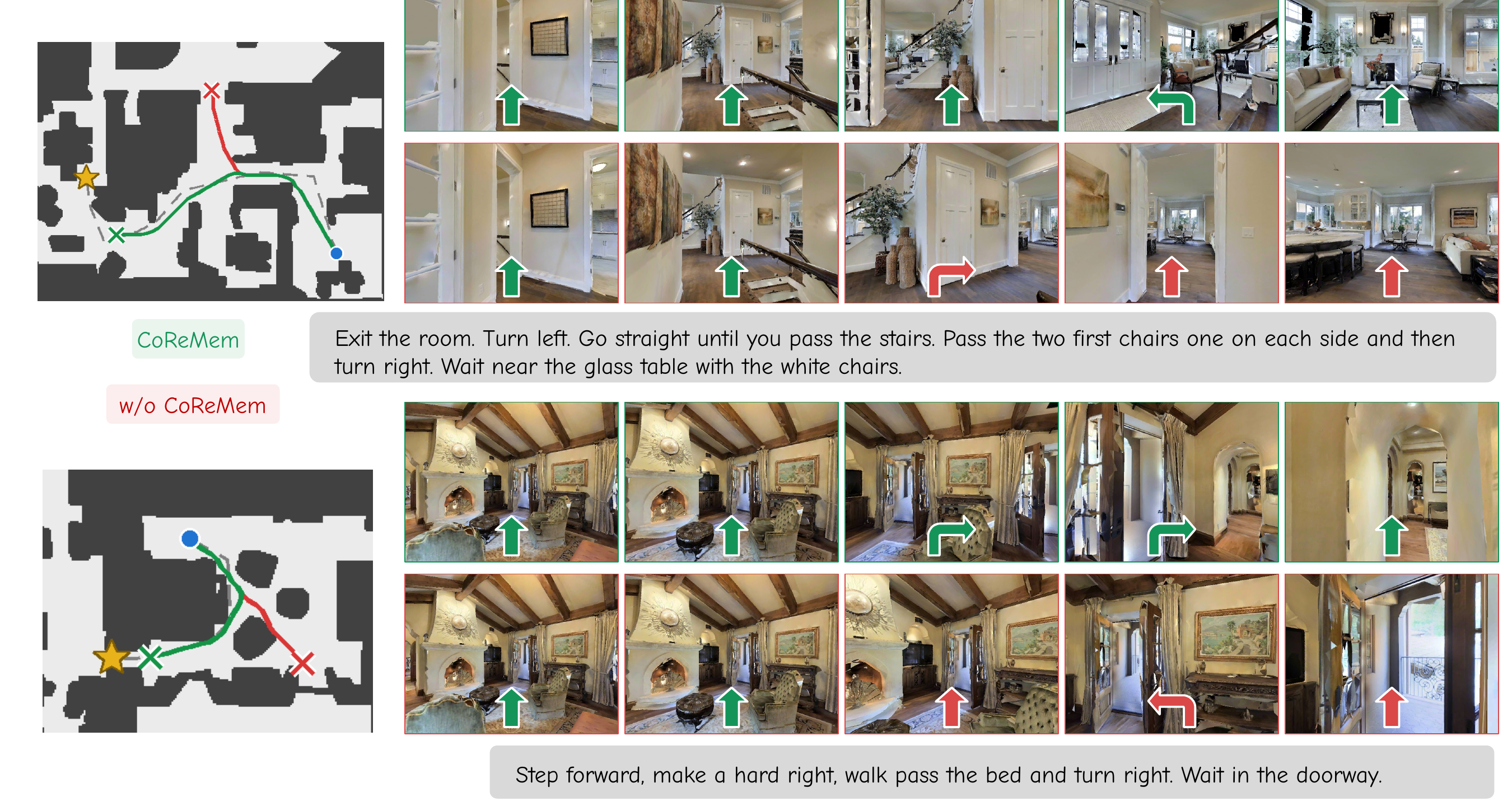}

    \caption{
    \textbf{Qualitative comparison with and without CoReMem.}
    Two navigation examples show the executed trajectories
    (left) and five selected RGB observations per method
    (right). Green and red paths indicate successful CoReMem
    and unsuccessful RGB-only rollouts, respectively;
    arrows indicate executed actions.
    Columns represent selected stages, not necessarily
    matched timesteps. Maps, reference routes, and goal
    markers are post-hoc visualizations, not the model's
    internal BEV or additional policy inputs.
    }
    \label{fig:coremem_rollout}
\end{figure*}
All ablations use R2R-CE. We study geometric BEV and multi-resolution organization, spatial-node budgets, and node-type composition. 

\begin{table}[t]
\centering
\caption{
Ablation of spatial memory and geometric organization on R2R-CE. Nav Backbone uses no map conditioning; Single-scale uses a persistent 1\,m grid, while Full uses coverage-aware multi-resolution selection. BEV and MR denote bird's-eye view and multi-resolution; NE is in meters and OSR/SR/SPL are percentages.
}
\label{tab:coremem_bev}
\small\setlength{\tabcolsep}{1pt}
\renewcommand{\arraystretch}{1.05}
\begin{tabular*}{\columnwidth}{@{\extracolsep{\fill}}lcccccc@{}}
\toprule
Variant & BEV & MR & NE ($\mathrm{m}$)$\downarrow$ & OSR (\%)$\uparrow$ & SR (\%)$\uparrow$ & SPL (\%)$\uparrow$\\
\midrule
Nav Backbone & $\times$ & $\times$ & 4.92 & 63.1 & 59.3 & 52.7\\
Single-scale & $\checkmark$ & $\times$ & 4.68 & 64.8 & 60.9 & 54.2\\
Full & $\checkmark$ & $\checkmark$ & 4.55 & 68.9 & 63.8 & 57.6\\
\bottomrule
\end{tabular*}
\end{table}

\paragraph{Spatial memory and multi-resolution organization.}
Table~\ref{tab:coremem_bev} compares the navigation backbone without map conditioning,
a single-scale map variant, and the full CoReMem model.
The single-scale variant selects at most 80 nearby geometric cells
from a persistent 1\,m grid while retaining the object and region
nodes and the spatial encoder.
Compared with the navigation backbone, this variant improves SR
and SPL by 1.6 and 1.5 percentage points, respectively.
Under the same geometric node budget, the full model further
increases SR from 60.9\% to 63.8\% and SPL from 54.2\% to 57.6\%,
while reducing NE from 4.68\,m to 4.55\,m and increasing OSR
from 64.8\% to 68.9\%.
Overall, CoReMem improves SR and SPL over the backbone by
4.5 and 4.9 percentage points, respectively.
The backbone comparison reflects the overall benefit of the
map-adaptation pipeline, whereas the single-scale comparison
supports the joint benefit of multi-resolution and coverage-aware
geometric selection, without isolating their individual effects.

\begin{table}[t]
\centering
\caption{Map-slot budgets on R2R-CE. $B_g$, $B_o$, and $B_r$ are geometry, object, and region slots; $N=B_g+B_o+B_r$. NE is in meters and OSR/SR/SPL are percentages.}
\label{tab:coremem_budget}
\small\setlength{\tabcolsep}{1pt}
\renewcommand{\arraystretch}{1.05}
\begin{tabular*}{\columnwidth}{@{\extracolsep{\fill}}lcccccc@{}}
\toprule
$(B_g,B_o,B_r)$ & $N$ & NE ($\mathrm{m}$)$\downarrow$ & OSR (\%)$\uparrow$ & SR (\%)$\uparrow$ & SPL (\%)$\uparrow$\\
\midrule
$(32,16,16)$ & 64 & 4.87 & 66.8 & 60.8 & 53.5\\
$(48,32,32)$ & 112 & 4.63 & 67.1 & 61.9 & 56.1\\
$(80,32,32)$ & 144 & 4.55 & 68.9 & 63.8 & 57.6\\
\bottomrule
\end{tabular*}
\end{table}

\paragraph{Effect of spatial-node budgets.}
Table~\ref{tab:coremem_budget} investigates the influence of spatial representation
budgets. Increasing the node allocation from 64 to 144
improves SR from 60.8\% to 63.8\% and SPL from 53.5\%
to 57.6\%, while reducing NE from 4.87\,m to 4.55\,m.
Notably, increasing the budget from 112 to 144 changes
only the number of geometric nodes, from 48 to 80,
while retaining 32 object and 32 region nodes.
This yields additional improvements of 1.9 and 1.5
percentage points in SR and SPL, respectively,
suggesting that greater geometric representation capacity
benefits navigation within the evaluated configurations.
Since smaller allocations also differ in object and region budgets, these results reflect the combined effects of representation capacity and node allocation rather than token count alone.

\begin{table}[t]
\centering
\caption{Node-type ablation on R2R-CE with 144 map slots. G/O/R denote geometry/object/region; NE is in meters and OSR/SR/SPL are percentages.}
\label{tab:coremem_types}
\small\setlength{\tabcolsep}{1pt}
\renewcommand{\arraystretch}{1.05}
\begin{tabular*}{\columnwidth}{@{\extracolsep{\fill}}ccccccc@{}}
\toprule
G & O & R & NE ($\mathrm{m}$)$\downarrow$ & OSR (\%)$\uparrow$ & SR (\%)$\uparrow$ & SPL (\%)$\uparrow$\\
\midrule
$\checkmark$ & $\times$ & $\times$ & 4.89 & 65.4 & 58.3 & 53.1\\
$\checkmark$ & $\checkmark$ & $\times$ & 4.68 & 66.3 & 60.5 & 55.7\\
$\checkmark$ & $\checkmark$ & $\checkmark$ & 4.55 & 68.9 & 63.8 & 57.6\\
\bottomrule
\end{tabular*}
\end{table}

\paragraph{Contribution of spatial node types.}
Table~\ref{tab:coremem_types} examines the complementary roles of geometry,
object, and region nodes. Geometric nodes alone
achieve 58.3\% SR and 53.1\% SPL. Introducing
object-centric memory increases these scores to 60.5\%
and 55.7\%, respectively, indicating the benefit of
incorporating cross-view semantic instances into
the spatial representation.

Adding observed region nodes improves
SR to 63.8\% and SPL to 57.6\%.
This suggests that representing an object's observed
spatial support provides information beyond
instance-level descriptors. 
Removing a node type also removes its associated
relations and auxiliary supervision, so these comparisons
measure the contribution of the corresponding node
branches as a whole.


\subsection{Qualitative Navigation Example}
\label{sec:qualitative}
Figure~\ref{fig:coremem_rollout} compares two R2R-CE
rollouts with and without CoReMem.
In the upper example, CoReMem continues past the stairs
toward the destination, whereas the RGB-only
baseline turns prematurely into a side room.
In the lower example, CoReMem approaches the target doorway,
while the baseline deviates toward the window area.
These cases illustrate differences in route selection
and instruction following, complementing quantitative
evaluation.

\section{Conclusion}

CoReMem integrates persistent multi-resolution geometry and object-centric semantics within a fixed node budget to guide a frozen navigation policy. On R2R-CE, it improves SR by 2.9 percentage points over the single-scale variant and by 4.5 percentage points over the backbone, demonstrating the benefits of heterogeneous spatial memory.

{\small
\bibliographystyle{ieeenat_fullname}
\bibliography{references_layout}
}


\clearpage

\setcounter{section}{0}
\setcounter{subsection}{0}
\setcounter{figure}{0}
\setcounter{table}{0}

\renewcommand{\thesection}{S\arabic{section}}
\renewcommand{\thefigure}{S\arabic{figure}}
\renewcommand{\thetable}{S\arabic{table}}

\renewcommand{\theHsection}{supp.\arabic{section}}
\renewcommand{\theHfigure}{supp.\arabic{figure}}
\renewcommand{\theHtable}{supp.\arabic{table}}

\makeatletter
\setlength{\@fptop}{0pt}
\setlength{\@dblfptop}{0pt}
\makeatother

\twocolumn[
    \begin{center}
        {\Large\bfseries Supplementary Material\par}
        \vspace{5mm}
    \end{center}
]


\section{Training Procedure and Configuration}
\label{sec:supp_training}

Training proceeds through RGB-based navigation adaptation of Qwen3-VL-4B,
followed by map-side optimization with the adapted policy frozen.
We specify a R2R-CE/ RxR-CE joint-training configuration
derived from Table~\ref{tab:supp_training}.

\subsection{RGB Navigation Backbone Adaptation}
\label{sec:supp_backbone}

Starting from Qwen3-VL-4B-Instruct, we adapt the model on
$4{,}284{,}488$ RGB-based examples.
The corpus contains $270{,}553$ R2R examples
($137{,}007$ navigation and $133{,}546$ inverse dynamics),
$546{,}423$ StreamVLN-RxR examples
($411{,}497$ navigation and $134{,}926$ inverse dynamics),
$3{,}321{,}208$ ScaleVLN examples
($1{,}685{,}763$ navigation and $1{,}635{,}445$ inverse dynamics),
and $146{,}304$ EnvDrop trajectory-summarization examples.
Inverse-dynamics training follows the NaVIDA implementation described in Section~4.1 of the main paper.
The merged corpus is shuffled using the training sampler, with source
contributions determined by these example counts.
The autoregressive objective supervises assistant-response tokens.

The language model, token embeddings, output head, visual merger, and
DeepStack mergers are updated, while the remaining vision-encoder
parameters are frozen.
Training uses AdamW with a peak learning rate of $5\times10^{-6}$,
a cosine schedule, and a warmup ratio of $0.03$.
Eight devices and four accumulation steps
yield an effective batch size of $64$.
One epoch completes $66{,}946$ optimizer updates.
The final checkpoint initializes the navigation policy for map-side training.

\begin{table}[!ht]
\centering
\caption{Training configuration. Stage~2 assumes the pre-counted joint dataset.}
\label{tab:supp_training}
\footnotesize
\setlength{\tabcolsep}{2.5pt}
\renewcommand{\arraystretch}{1.06}
\begin{tabularx}{\columnwidth}{@{}l*{2}{>{\raggedright\arraybackslash}X}@{}}
\toprule
Setting & Stage 1 & Stage 2\\
\midrule
Initialization & Qwen3-VL-4B-Instruct & Final Stage 1 policy\\
Trainable & LM and visual mergers & Map encoder, projection and heads\\
Examples & $4{,}284{,}488$ & $591{,}820$\\
AdamW LR & $5\times10^{-6}$ & $10^{-4}$ \\
LR schedule & Cosine & Constant\\
Warmup steps & $2{,}009$ & $0$\\
Effective batch & $64$ & $8$\\
Batch/GPU $\times$ accum. & $2\times4$ & $1\times2$\\
Epochs / updates & 1 / 66,946 & 2 / 147,956\\
Precision & BF16, ZeRO-2 & BF16 \& FP32\\
GPU & 8 H20 & 8 H20\\
\bottomrule
\end{tabularx}
\par\smallskip
\begin{minipage}{\columnwidth}\footnotesize
Both stages use AdamW with $(\beta_1,\beta_2)=(0.9,0.999)$,
$\epsilon=10^{-8}$, zero weight decay, gradient clipping at $1.0$,
and the final checkpoint. 
\end{minipage}
\end{table}

\subsection{Map-Augmented Data Generation}
\label{sec:supp_mapside}

We generate map-augmented training samples by replaying demonstrations
from R2R-CE and RxR-CE. The map is reset at the beginning of
each episode and incrementally updated using registered RGB-D
observations and agent poses. At each decision step, we cache the map
constructed from the observations available up to that step together
with the demonstrated action target. Perception uses GroundingDINO
Base with a vocabulary of $55$ phrases and SAM~2.1 Hiera Base+.
The resulting map representation contains up to $80$ geometry,
$32$ object, and $32$ region nodes.

The joint cache contains $591{,}820$ decisions from
$30{,}815$ instruction episodes and $10{,}271$ dataset-specific
trajectories across $61$ training scenes. It combines all
$137{,}200$ R2R-CE decisions from the two internal partitions
($127{,}274$ and $9{,}926$) with $454{,}620$ RxR-CE
decisions obtained by chunking demonstrated actions for
\texttt{en-US} and \texttt{en-IN} guide instructions.
Episode and trajectory identifiers are kept separate for the two datasets. 

\subsection{Joint Map-Side Training}
\label{sec:supp_joint_training}

We jointly train the map-side components on the combined decision
samples while keeping the Stage~1 navigation policy and perception
models frozen. The map encoder, its $2560$-dimensional projection,
and the auxiliary heads are randomly initialized. Gradients from
the teacher-forced action loss propagate through the frozen policy
to the map encoder and projection. Geometry and semantic masking
are applied independently with probability $0.25$ each. Following
Sec.~3.5 of the main paper, the action, semantic, geometry, relation,
and observation--text losses are weighted by $1$, $0.1$, $0.1$,
$0.05$, and $0.1$, respectively.

Training runs for two epochs with an effective batch size of $8$.
Each epoch shuffles the combined dataset and visits every retained
decision once, so the contribution of each dataset is proportional
to its retained sample count. 
of training visits, respectively. For $591{,}820$ retained decisions,
two epochs yield $1{,}183{,}640$ sample visits and
$2\lceil591{,}820/8\rceil = 147{,}956$ optimizer updates.
The final update of each epoch contains four samples, with its
loss normalized by the actual sample count. For full updates,
a per-device micro-batch size of $1$ and $8/G$ gradient-accumulation
steps maintain the effective batch size across
$G\in\{1,2,4,8\}$ GPUs. The final checkpoint is designated for
evaluation on the \texttt{val\_unseen} splits of both benchmarks.

\onecolumn
\section{Navigation and BEV Visualization}
\label{sec:supp_navigation_bev}

\noindent
Figure~\ref{fig:supp_navigation_bev} follows two successful R2R-CE
\texttt{val\_unseen} episodes from the R2R-trained checkpoint.
In Episode (a) the agent makes successive turns from a bathroom to a
kitchen counter. In Episode (b) it passes between the kitchen and the
couch before turning toward the final doorway.

\par\smallskip\noindent
\begin{minipage}{\linewidth}
\centering
\includegraphics[width=\linewidth,height=.745\textheight,keepaspectratio]{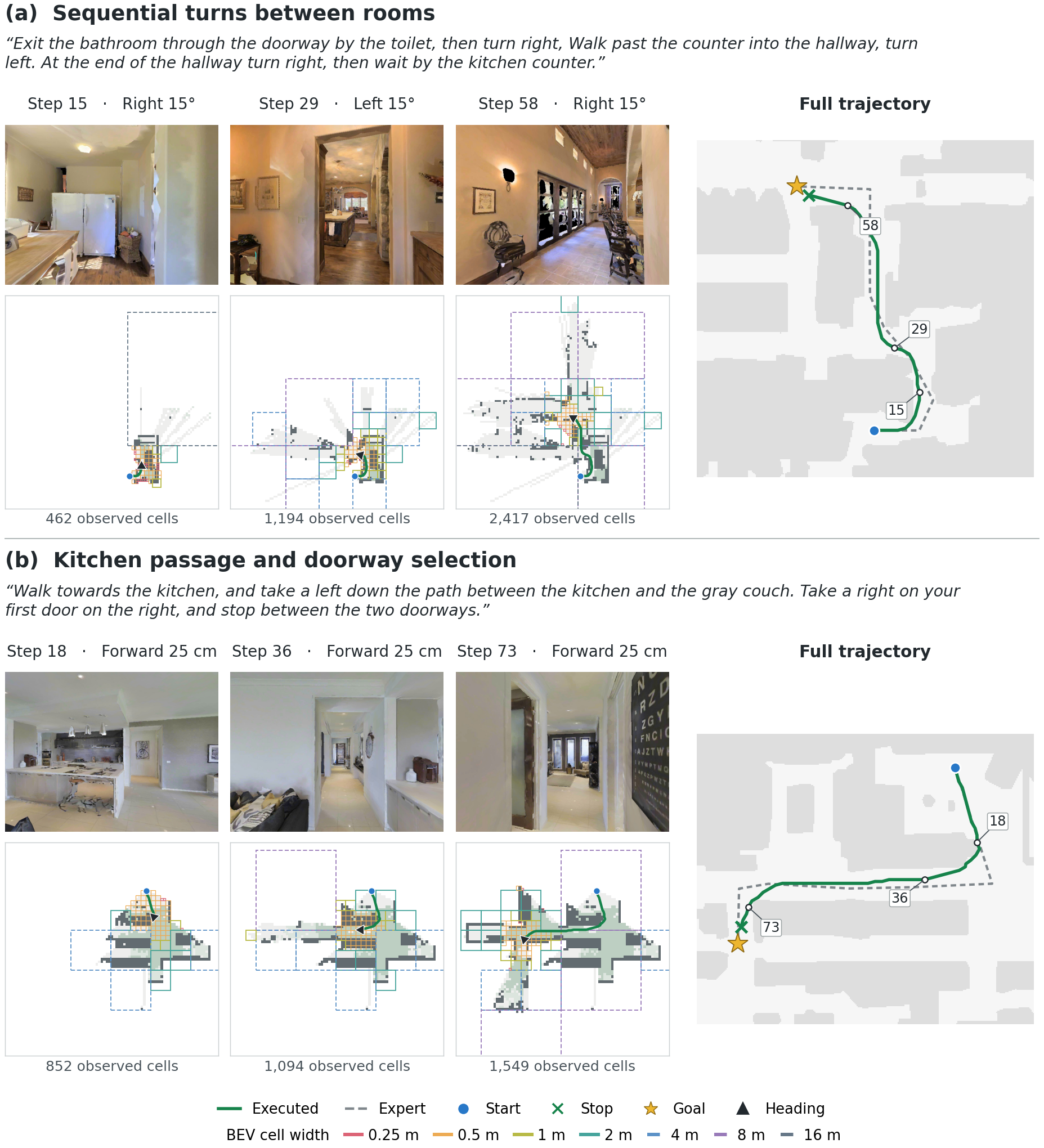}
\captionof{figure}{Each RGB image shows the observation immediately before
the indicated primitive action. Directly below it, the BEV shows accumulated
depth evidence and the selected geometry nodes in a fixed world-coordinate
window for that episode. Gray fill denotes unresolved evidence, green
shades indicate floor support, and dark gray indicates obstacles at body
height. Colored outlines encode node width. At right, the step labels locate
the same observations on the completed route over the Habitat navmesh.}
\label{fig:supp_navigation_bev}
\end{minipage}

\end{document}